\documentclass[runningheads]{llncs}

\usepackage[T1]{fontenc}
\usepackage{newtxtext}
\usepackage[varvw]{newtxmath}
\usepackage{graphicx}
\usepackage{hyperref}
\usepackage{color}

\usepackage{acro}
\usepackage[british]{babel}
\usepackage{booktabs}
\usepackage{cleveref}
\usepackage{csquotes}
\usepackage[en-GB]{datetime2}
\usepackage[inline]{enumitem}
\usepackage[shortcuts]{extdash}
\usepackage{multirow}
\usepackage[all]{nowidow}
\usepackage{siunitx}
\usepackage{threeparttable}
\usepackage[table]{xcolor}

\DeclareAcronym{cip-dmd}{
  long=Center for industrial Productivity Discrete Manufacturing Dataset,
  short=CiP-DMD,
}
\DeclareAcronym{cot}{
  long=chain-of-thought,
  short=CoT,
}
\DeclareAcronym{csv}{
  long=comma-separated values,
  short=CSV,
}
\DeclareAcronym{gpu}{
  long=graphics processing unit,
  short=GPU,
}
\DeclareAcronym{iri}{
  long=Internationalized Resource Identifier,
  short=IRI,
}
\DeclareAcronym{json}{
  long=JavaScript Object Notation,
  short=\textsc{Json},
}
\DeclareAcronym{lora}{
  long=low-rank adaptation,
  short=LoRA,
}
\DeclareAcronym{os}{
  long=one-shot,
  short=OS,
}
\DeclareAcronym{zs}{
  long=zero-shot,
  short=ZS,
}

\DTMlangsetup[en-GB]{ord=omit}

\definecolor{my_green}{HTML}{36B700}
\definecolor{my_lightgray}{HTML}{EDEDED}
\definecolor{my_red}{HTML}{E77173}

\newcommand{\ci}[2]{\(\mathrm{CI}_{\qty{95}{\percent}} = [\num{#1}, \num{#2}]\)}
\newcommand{\dif}[2]{\Delta(\text{#1}, \text{#2})}
\newcommand{\green}[2]{\cellcolor{my_green!#1!my_lightgray} #2}
\newcommand{\red}[2]{\cellcolor{my_red!#1!my_lightgray} #2}

\begin{document}

\title{Form, Definitions, Structure: What an Ontology Adds for Small Language Models on Manufacturing Logs}
\titlerunning{Form, Definitions, Structure: What an Ontology Adds for Small Language Models}

\author{
  Martino~M.~L.~Pulici\inst{1,2}\orcidID{0009-0009-4533-7495} \and
  Diego~Rincon-Yanez\inst{3}\orcidID{0000-0002-8982-1678} \and
  Wilma~J.~Schmidt\inst{1,4}\orcidID{0009-0001-0872-4578} \and
  Cuong~Xuan~Chu\inst{1}\orcidID{0009-0006-6487-9829} \and
  Evgeny~Kharlamov\inst{1,5}\orcidID{0000-0003-3247-4166} \and
  Volker~Tresp\inst{2,6}\orcidID{0000-0001-9428-3686}
}
\authorrunning{M.\ M.\ L.\ Pulici et al.}
\institute{
  Bosch Center for Artificial Intelligence, Renningen, Germany \email{martino.pulici@de.bosch.com} \and
  LMU Munich, Munich, Germany \and
  WU Vienna University of Economics and Business, Vienna, Austria \and
  Freie Universität Berlin, Berlin, Germany \and
  University of Oslo, Oslo, Norway \and
  Munich Center for Machine Learning, Munich, Germany
}

\maketitle

\begin{abstract}
  Open small language models can turn shop-floor text into a knowledge graph inside the plant, usually grounded by the domain's ontology in their prompt; how much the ontology itself adds, beyond the names of its terms, is rarely isolated.
  We measure it on the \acs{cip-dmd} production logs, where five open models of at most \qty{10}{B} parameters map each entry to its actions and components; each model, prompted in three styles, receives the ontology's names or the full ontology and is scored on real rows, on paraphrases without the vocabulary's trigger words, and on quality data.
  None of the three pre-registered claims holds: on this dataset the full ontology shows no detectable gain over its names.
  A repair turn with the validator's feedback, added after these results, raised interpretation \(F_1\) by at least \num{0.05} with a confidence interval above zero in one of the five models per style, short of the three its claim required.
  With decoding constrained to one \acs{json} schema, so that every output parsed, the full ontology cleared the same bar in at most three of the five models per style, short of the four required.
  Of the steps from the names to the full ontology, only the definitions as plain lines count, with zero-shot prompting on the real rows, and an adapter that stores the ontology shows no detectable effect on interpretation; both are report-only.
  The measured gains rest on the output form, the definitions, and the trigger words they quote more than on the ontology's structure.

  \keywords{Small language models \and Ontologies \and Knowledge graph construction \and Manufacturing.}
\end{abstract}

\acresetall{}

\section{Introduction}

Open small language models of at most \qty{10}{B} parameters are an attractive way to turn shop-floor text into a knowledge graph, since the data never leave the plant and each log entry needs one call to a model that fits on a single \ac{gpu}~\cite{belcak2025small,wang2025comprehensive}; the usual way to ground such a model in a domain is to place the domain's ontology in its prompt~\cite{bhattacharya2026ontology,pan2024unifying}.
How much of the result the ontology itself contributes (as opposed to the names of its terms or the form in which the answer is written) is rarely isolated, because a prompt that carries the full ontology also differs from one without it in length, in the conventions it suggests, and in how often the output parses at all.

We measure it on the production logs of a real manufacturing line in the \ac{cip-dmd} dataset~\cite{jourdan2024new}, whose free-text entries record what operators did to a milling, a sawing, and a turning machine.
The task is to map each entry to the actions it reports, each with a type and a component from \texttt{logx}, a small vocabulary module that extends the dataset's ontology; two annotators agreed on every row, and the gold of every other field is generated by code from the sources.
Five open models receive either the ontology's names alone or the full ontology in zero-shot, one-shot, and chain-of-thought prompting.

None of the three pre-registered claims of this comparison, which we call the core, holds overall: on this dataset the full ontology shows no detectable gain over its names on the real rows, on paraphrases that avoid the vocabulary's trigger words, or on the quality data.
The paper therefore asks what the gains that do appear rest on, and it answers with four increments, each designed after the results before it.

Our contributions are:
\begin{itemize}
  \item A pre-registered in-use evaluation on real \ac{cip-dmd} production logs: five open models of at most \qty{10}{B} parameters, three prompting styles, and the ontology's names against the full ontology, with a two-annotator interpretation gold, a paraphrase set without the trigger words, and the quality rows; it finds no detectable difference between the two conditions on this dataset.
  \item An account of what the measured gains rest on: under free Turtle~\cite{rdf}, syntax errors and truncated outputs enter the contrasts as differences in interpretation; with decoding constrained to one \ac{json}~\cite{bray2017rfc} schema of the actions, every output parses, and the full ontology's addition then counts in at most three of the five models per style; of the steps from the names to the full ontology, only adding the definitions of \texttt{logx} as plain lines counts, in four of the five models, with zero-shot prompting on the real rows.
  \item Two further increments: one repair turn with a validator's feedback, which counts in one model per style, two of those three gains through syntax or truncation; and a \ac{lora} adapter~\cite{hu2022lora} that stores the ontology, whose use in interpreting the logs we do not detect.
  \item The artefacts: \texttt{logx}, the annotation guide, the paraphrase set, the frozen pipeline, and a registry that holds every number printed in this paper.
\end{itemize}

\Cref{sec:data} describes the data, the gold, and its annotation, \cref{sec:conditions} the models, the two conditions, and the pre-registration, and \cref{sec:method} the scoring and the four increments; \cref{sec:results} reports the results, \cref{sec:discussion} discusses what they rest on and where they stop, and \cref{sec:related} places the study in related work.

\section{Data and Annotation}\label{sec:data}

\subsubsection{Sources.}
\Ac{cip-dmd} records the discrete production of a learning factory, with the process data, quality data, and production logs of its machines~\cite{jourdan2024new}; we use the three English production logs\---of a milling (\num{22} rows), a sawing (three rows), and a turning machine (six rows)\---and the milling quality data, \num{846} lines of a \ac{csv} file~\cite{shafranovich2005rfc} for \num{845} cylinder bottoms (\cref{tab:T2}).
A log row gives a date, a time, and a short event text written by an operator.
The first milling row is the one-shot exemplar and is never scored, which leaves \num{30} test rows in \num{23} distinct texts once case is folded; rows with the same text form one group of the bootstrap, so that a repeated entry counts once in an interval.
Of the quality parts, \num{673} are test parts, \num{168} development parts drawn with a fixed seed, and three the exemplar's; part \texttt{124802} is unscored, because its two lines in the \ac{csv} disagree, and its gold takes the values of the dataset's metadata file, with which the \ac{csv} agrees on \num{843} of the \num{844} parts the two share.
The dataset's public repository also holds German originals of the sawing and turning logs, which record part counts, scrap, and tool breakage that the English rows drop; we did not annotate them, so the logs we score are the cleaned English ones.

\begin{table}
  \centering

  \begin{threeparttable}
    \caption{Test sources and their gold.}\label{tab:T2}

    \begin{tabular}{l *{2}{S[table-format=3.0]} S[table-format=2.0] S[table-format=5.0] l}
      \toprule
      Source        & {Rows} & {Groups} & {Actions} & {Triples} & Agreement \\
      \midrule
      Real log rows & 30     & 23       & 34        & 109       & Identical on all \num{31} rows\tnote{*} \\
      Paraphrases   & 67     & 23       & 79        & 258       & \num{181}/\num{183} cells, \num{67}/\num{69} items\tnote{\dag} \\
      Quality parts & 673    & 673      & {---}     & 17498     & Generated, not annotated \\
      \bottomrule
    \end{tabular}

    \begin{tablenotes}[flushleft]
      \setlength\labelsep{0pt}
    \item \emph{Note}:
      Groups are the bootstrap clusters: one case-folded text, a paraphrase joining its original's, or one quality part.
      Triples are those of the scored~layer.
    \item[*] The gold generated from the annotation was then checked row by row: all \num{31} correct, the exemplar included.
    \item[\dag] Blind annotation against the inherited gold over all \num{69} drafted items; the two in dispute were dropped.
    \end{tablenotes}
  \end{threeparttable}
\end{table}

\subsubsection{Ontology and Generated Gold.}
The dataset ontology is the manufacturing ontology that one of the authors built from the dataset's schema, with two corrections (a declared machine-identifier property and a date-time range on the event date); the gold of every transcribed field and of the quality data is generated from the source files by code.
On the milling sources this gold has \num{22111} instance triples, against \num{22114} in a graph that one of the authors had built by hand from the same files before the generator existed; after normalization the two differ only by the three values of part \texttt{124802} that the generator drops, and the evaluation's validator finds no violation in the \num{22287} triples it checks.
Because this gold is a deterministic function of each row, a script reproduces the transcription and quality layers exactly, and a model given the full ontology receives the very ontology the gold was written against; neither layer can therefore show what a model understands, so the primary endpoint is the interpretation layer described next.

\subsubsection{The Interpretation Layer.}
\texttt{logx} imports the ontology unchanged and adds an action class with six subclasses (Replacement, Indexing, Adjustment, Lubrication, Cleaning, and Fault) and \num{13} component individuals, among them the whole machine and its control software.
Four properties link an event to its actions and an action to its component, its revolver position, and whether it restores a tool used before.
Each class carries a comment that defines it and quotes the words by which the logs signal it, such as \enquote{replaced}, \enquote{changed}, and \enquote{new} for Replacement.
Two of the authors annotated all \num{31} log rows independently in a spreadsheet, from a one-page guide and before any model had seen them; the two sheets were identical on all \num{31} rows.
The \num{30} test rows carry \num{34} actions and \num{109} interpretation triples.

\subsubsection{Paraphrases.}
Since \texttt{logx}'s comments quote the trigger words, the real rows sit close to a keyword mapping.
To test interpretation without those cues, as an invariance test in the sense of CheckList~\cite{ribeiro2020beyond}, Claude Opus 5.5~\cite{anthropic2026introducing} drafted three rewordings of each of the \num{23} distinct test texts (\num{69} items) that keep the meaning and the gold but use none of the action words or class names of \texttt{logx}; one of the authors then annotated them blind from the guide, agreeing with the inherited gold on \num{181} of \num{183} filled cells and on \num{67} of \num{69} items.
The two items on which the annotation disagreed were dropped as ambiguous, which leaves \num{67} paraphrases in \num{23} bootstrap groups, one per original text.

\section{Conditions and Pre-Registration}\label{sec:conditions}

\subsubsection{Models.}
The five models are the newest releases on \DTMdate{2026-11-09} that are dense, have at most \qty{10}{B} parameters, come one per family, and can be served by vLLM~\cite{kwon2023efficient}: \textbf{Nemotron-Nano-9B-v2}~\cite{nvidia2025nvidia,nvidia2025accurate}, \textbf{Ministral-3-8B-Instruct-2512}~\cite{mistral2025ministral,mistralai2026ministral}, \textbf{Qwen3.5-9B}~\cite{qwen2026qwen35,qwenteam2026qwen35}, \textbf{Gemma-4-E4B-it}~\cite{gemmateam2026gemma,google2026gemma}, and \textbf{Granite-4.2-8B}~\cite{granite,ibm2026granite}, in order of release, the order we keep throughout.
Every cell, one model in one condition and style, runs on one \ac{gpu} type with greedy decoding, one row per call, and one request at a time; outputs are capped at \num{4096} tokens\---an output cut at the cap being scored like any other.

\subsubsection{Conditions.}
\textbf{B0} gives the model the sorted prefixed names of the classes, properties, and component individuals of the dataset ontology and \texttt{logx}, with no definition, hierarchy, domain, or range; \textbf{B1} gives both files verbatim in Turtle.
Everything else is identical in the two conditions: the task, six annotation conventions from the guide that name no action class (among them one action per verb\--component pair, and a reported fault as an action of its own), the row's own instance \acp{iri}~\cite{duerst2005rfc} and the \acp{iri} its actions must take, a line on notation, and the request for Turtle in one block; quality rows receive the dataset ontology without \texttt{logx}.
We chose the names rather than no vocabulary as the baseline because matching by local name would otherwise make B1 win by construction.
Each condition runs with \textbf{\ac{zs}}, \textbf{\ac{os}}, and \textbf{\ac{cot}} prompting; the one-shot example is the first milling row with the three exemplar parts and their gold, and \ac{cot} asks for reasoning before the Turtle.

\subsubsection{Pre-registration.}
Before any test call we committed the criteria and a manifest that hashes the code, the gold, the ontologies, and every test prompt.
Claim \textbf{C1} compares B1 with B0 on interpretation \(F_1\) over the real rows, \textbf{C1p} on the paraphrases, and \textbf{C1q} on quality \(F_1\) over the test parts; the keyword baseline and the levels beside it answer \textbf{C2} without a verdict.
For each model and style the first run is scored.
A paired cluster bootstrap over the text groups (the parts for C1q) with \num{10000} resamples gives a \qty{95}{\percent} percentile confidence interval (\(\mathrm{CI}_{\qty{95}{\percent}}\)) of \(\Delta = \text{B1} - \text{B0}\), the difference in \(F_1\); for any other two conditions X and Y we write \(\Delta(\text{X}, \text{Y}) = \text{X} - \text{Y}\).
A difference counts if its interval lies above zero and its point estimate reaches \(\delta = \num{0.05}\), the smallest gain of interest that we fixed in advance.
A claim holds in a style if it counts in four of the five models, and holds overall if it holds in two of the three styles.
The log sources ran twice more to measure nondeterminism, and each job first re-ran its model's anchor on ten made-up development entries; a mismatch after a change of environment set the job's runs aside for a re-run.
The prompts were revised once, identically in both conditions, after one sweep of every model, condition, and style over the development entries, and then frozen.
We designed four increments after reading the core results (\cref{sec:method}): the repair turn \textbf{V}, constrained decoding \textbf{J}, the definition ladder and two-step \textbf{K}, and the adapter \textbf{L}.
Their conditions carry the increment's capital letter as a suffix, whereas claims mark their data with a lowercase suffix (p for the paraphrases, q for quality).
The repair turn and constrained decoding come with claims of their own, and the ladder and the adapter are report-only; each increment's criteria and manifest were committed before its first test call.

\section{Method}\label{sec:method}

\subsubsection{Scoring.}
We split the triples of each row into layers.
The triples of a log row that use a \texttt{logx} term or an action node form the interpretation layer, which the model must infer from the text; the others copy the row's fields and form the transcription layer.
The triples of a quality row form the quality layer.
The primary measure is micro \(F_1\) of the interpretation layer over the test log rows.
Outputs are parsed strictly by RDFLib~\cite{krech2026rdflib}, so an output that does not parse scores as empty.
Terms match on their trimmed, case-folded local names, numbers as decimals, and date-times in canonical form; a predicted type that is a strict superclass of a gold type of the same node is ignored, since it is true in either condition.
Beside it we report
\begin{enumerate*}[label= (\emph{\alph*})]
\item transcription and quality \(F_1\);
\item a salvaged \(F_1\), which parses a failed output statement by statement;
\item an order-free \(F_1\), which aligns predicted with gold actions within a row;
\item the share of outputs that parse or were cut at the limit;
\item the violations found by an evaluation-only validator of domains, ranges, unknown terms, and malformed literals;
\item the counts of committed failure types; and
\item input and output tokens, which we compare only within a model.
\end{enumerate*}
Two reference cells need no model: the deterministic mapping (which copies the transcribed fields and interprets nothing) and a keyword baseline whose rules use only \texttt{logx}'s labels and the words its comments quote.

\subsubsection{Repair Turn.}
The repair turn V keeps B1's prompt and takes the core's B1 output as its first turn; the frozen strict parser and the evaluation's validator, which the core never shows a model, then check that output, and each row that does not parse or holds a violating triple gets one repair turn.
The feedback is fixed text that gives the parser's error or each violating triple with its reasons, says whether the output was cut at the limit, and contains nothing from the gold.
The repair replaces the first output and is scored as is, with the core's decoding and output cap of \num{4096} tokens.
Over the \num{15} cells of five models and three styles, \num{481} of the \num{1455} first outputs on real and paraphrased rows failed the check and received a repair turn.
Claim \textbf{C8} compares V with B1 on C1's measure, rows, groups, interval, and \(\delta\), but holds in a style if it counts in three of the five models rather than four.
A model can count only if the check flags rows in at least four of the \num{23} groups, since with fewer of them so many bootstrap resamples contain none, each giving a difference of exactly zero, that the interval's lower bound cannot rise above zero; the core's B1 outputs\---read without the gold before any call of V\---left at most three, one, and four such models in \ac{zs}, \ac{os}, and \ac{cot} respectively.

\subsubsection{Constrained Decoding.}
After the core and repair results had been read, we designed \textbf{B0J} and \textbf{B1J} (J for \ac{json}), which keep B0's and B1's vocabulary blocks but ask for the actions of a log row as one \ac{json} object.
The server holds decoding to one \ac{json} schema per style (vLLM's XGrammar backend~\cite{dong2025xgrammar}, whitespace disabled): a list of at most eight actions, each with a type and a component drawn from the class and individual names that B0's prompt already lists, an optional revolver position, and an optional flag for a restored component; with \ac{cot}, a reasoning field of at most \num{3000} characters comes first.
The decoder admits no escape sequence inside a string of bounded length, so the reasoning field could hold no quotation mark, backslash, or line break.
Committed code converts each list into triples, writing the action \acp{iri} and their links itself, and the frozen scorer scores them as it scores the core's outputs; J therefore measures the interpretation layer alone, and the machine can no longer be given as a component.
Over the \num{30} cells of five models, two conditions, and three styles, all \num{2910} outputs were valid \ac{json} that passed our own check against the schema, and none was cut at the cap of \num{4096} tokens.
Claims \textbf{C9} and \textbf{C9p} compare B1J with B0J as C1 and C1p compare B1 with B0, on the same rows, groups, interval, and \(\delta\).
Each holds in a style if it counts in four of the five models, and overall if it holds in two of the three styles.
As the rule states, a contrast can count only if the two conditions' row scores differ in at least four groups.

\subsubsection{Definition Ladder and Two-Step.}
Increment K, the ladder and the two-step, was designed before any constrained result was read and is report-only; it keeps J's decoding, schema, conversion, and scoring, and adds four conditions.
Two of them form a ladder between B0J and B1J\@: \textbf{DJ} adds \texttt{logx}'s comments to the names as plain lines, and \textbf{LJ} adds \texttt{logx} in full Turtle, with labels, hierarchy, domains, and ranges, so that the steps read names, definitions, \texttt{logx}, and the full ontology.
The other two decompose the task: in \textbf{B0T} and \textbf{B1T} a first call, given no vocabulary, lists the row's actions in plain words, while a second call maps that list under B0J's or B1J's prompt and schema.
Each contrast is reported with C1's interval and with the flag that the decision rule would raise, on the real rows and the paraphrases, without a verdict.

\subsubsection{Ontology in an Adapter.}
The adapter pilot L, report-only and on Qwen alone, asks whether an ontology stored in the weights is used to interpret new text.
One \ac{lora} adapter was trained on a templated corpus generated from the dataset ontology and \texttt{logx} only, in the configuration of Pulici et al.~\cite{pulici2026storage} (rank eight, ten epochs).
The corpus states each fact as one clause and asks it in three wordings, two of them trained and one held out; the adapter's hash was recorded before any L test call.
Condition \textbf{AJ} sends B0J's messages to the adapter, and \textbf{B0JL} sends them to the base model on the same server with \ac{lora} enabled, both under J's decoding.
We report \(\dif{AJ}{B0JL}\), \(\dif{AJ}{B1J}\), and \(\dif{B0JL}{B0J}\) with C1's interval, beside a closed-book probe in which the adapter and the base model answer the trained and the held-out questions.

\section{Results}\label{sec:results}

\subsection{Core}

\subsubsection{Claims.}
None of the three core claims holds (\cref{tab:T3,tab:T3p,tab:T4}).
C1 counts in two of the five models in \ac{zs}, in one in \ac{os}, and in three in \ac{cot}, so it holds in no style; C1p holds in \ac{cot}, where it counts in four of the five models, but it counts in one model in \ac{zs} and in none in \ac{os}, so it holds in one style where two are required.
The rule compares the unrounded difference with \(\delta\): for Qwen in \ac{os} on the paraphrases \(\Delta = \num{13} / \num{262} \approx \num{+0.0496}\), which therefore does not count, although \cref{tab:T3p} rounds it to \num{+0.050} for printing.

\begin{table}
  \centering

  \begin{threeparttable}
    \caption{Interpretation \(F_1\) of B0 and B1 on the real log rows (C1).}\label{tab:T3}

    \begin{tabular}{l l *{2}{S[table-format=1.3]} S[table-format=-1.3] c *{3}{S[table-format=2.0]}}
      \toprule
                                 &                         &                        &                        &                                &                                                        & \multicolumn{3}{c}{Groups\tnote{*}} \\
      \cmidrule(lr){7-9}
      \multirow{-2}{*}{Style}    & \multirow{-2}{*}{Model} & {\multirow{-2}{*}{B0}} & {\multirow{-2}{*}{B1}} & {\multirow{-2}{*}{\(\Delta\)}} & \multirow{-2}{*}{\(\mathrm{CI}_{\qty{95}{\percent}}\)} & {B} & {T} & {L} \\
      \midrule
      \multirow{5}{*}{\acs{zs}}  & Nemotron                & 0.452                  & \red{49}{0.169}        & \red{49}{-0.283}               & \([-0.395, -0.189]\)                                   & 1   & 0   & 22 \\
                                 & Ministral               & 0.940                  & 0.948                  & +0.008                         & \([-0.042, +0.053]\)                                   & 5   & 13  & 5 \\
                                 & Qwen                    & 0.688                  & \green{51}{0.982}      & \green{51}{+0.294}             & \([+0.224, +0.355]\)                                   & 18  & 5   & 0 \\
                                 & Gemma                   & 0.719                  & 0.718                  & -0.001                         & \([-0.150, +0.180]\)                                   & 6   & 4   & 13 \\
                                 & Granite                 & 0.484                  & \green{23}{0.615}      & \green{23}{+0.131}             & \([+0.008, +0.272]\)                                   & 12  & 5   & 6 \\
      \midrule
      \multirow{5}{*}{\acs{os}}  & Nemotron                & 0.798                  & 0.844                  & +0.046                         & \([-0.073, +0.147]\)                                   & 4   & 17  & 2 \\
                                 & Ministral               & 0.939                  & 0.900                  & -0.038                         & \([-0.150, +0.049]\)                                   & 5   & 13  & 5 \\
                                 & Qwen                    & 0.933                  & \green{11}{0.995}      & \green{11}{+0.063}             & \([+0.018, +0.106]\)                                   & 6   & 17  & 0 \\
                                 & Gemma                   & 0.855                  & 0.882                  & +0.027                         & \([-0.090, +0.130]\)                                   & 3   & 19  & 1 \\
                                 & Granite                 & 0.857                  & 0.915                  & +0.058                         & \([-0.026, +0.142]\)                                   & 4   & 16  & 3 \\
      \midrule
      \multirow{5}{*}{\acs{cot}} & Nemotron                & 0.321                  & 0.375                  & +0.054                         & \([-0.031, +0.127]\)                                   & 12  & 5   & 6 \\
                                 & Ministral               & 0.913                  & 0.982                  & +0.068                         & \([-0.010, +0.141]\)                                   & 6   & 16  & 1 \\
                                 & Qwen                    & 0.833                  & \green{26}{0.982}      & \green{26}{+0.148}             & \([+0.077, +0.228]\)                                   & 11  & 12  & 0 \\
                                 & Gemma                   & 0.829                  & \green{19}{0.941}      & \green{19}{+0.111}             & \([+0.017, +0.192]\)                                   & 11  & 9   & 3 \\
                                 & Granite\tnote{\dag}     & 0.000                  & \green{77}{0.449}      & \green{77}{+0.449}             & \([+0.281, +0.597]\)                                   & 10  & 13  & 0 \\
      \bottomrule
    \end{tabular}

    \begin{tablenotes}[flushleft]
      \setlength\labelsep{0pt}
    \item \emph{Note}:
      Green: \(\Delta\) counts (\(\mathrm{CI}_{\qty{95}{\percent}}\) above zero, unrounded \(\Delta \geq \delta = \num{0.05}\)); red: interval below zero; white: \(\Delta\) does not count (interval includes zero or \(\Delta < \delta\)); darker is larger.
    \item[*] Text groups in which B1 beats (B), ties with (T), or loses to (L)~B0.
    \item[\dag] Every B0 output ran to the limit of \num{4096} tokens, and one of the \num{30}~parses.
    \end{tablenotes}
  \end{threeparttable}
\end{table}

\begin{table}
  \centering

  \begin{threeparttable}
    \caption{Interpretation \(F_1\) of B0 and B1 on the paraphrases (C1p).}\label{tab:T3p}

    \begin{tabular}{l l *{2}{S[table-format=1.3]} S[table-format=-1.3] c *{3}{S[table-format=2.0]}}
      \toprule
                                 &                         &                        &                        &                                &                                                        & \multicolumn{3}{c}{Groups\tnote{*}} \\
      \cmidrule(lr){7-9}
      \multirow{-2}{*}{Style}    & \multirow{-2}{*}{Model} & {\multirow{-2}{*}{B0}} & {\multirow{-2}{*}{B1}} & {\multirow{-2}{*}{\(\Delta\)}} & \multirow{-2}{*}{\(\mathrm{CI}_{\qty{95}{\percent}}\)} & {B} & {T} & {L} \\
      \midrule
      \multirow{5}{*}{\acs{zs}}  & Nemotron                & 0.443                  & \red{45}{0.181}        & \red{45}{-0.262}               & \([-0.332, -0.191]\)                                   & 1   & 0   & 22 \\
                                 & Ministral               & 0.914                  & 0.956                  & +0.042                         & \([-0.000, +0.092]\)                                   & 9   & 10  & 4 \\
                                 & Qwen                    & 0.704                  & \green{42}{0.948}      & \green{42}{+0.244}             & \([+0.195, +0.294]\)                                   & 21  & 2   & 0 \\
                                 & Gemma                   & 0.747                  & 0.823                  & +0.076                         & \([-0.024, +0.170]\)                                   & 10  & 4   & 9 \\
                                 & Granite                 & 0.616                  & 0.570                  & -0.046                         & \([-0.108, +0.018]\)                                   & 7   & 1   & 15 \\
      \midrule
      \multirow{5}{*}{\acs{os}}  & Nemotron                & 0.730                  & 0.743                  & +0.012                         & \([-0.043, +0.076]\)                                   & 4   & 14  & 5 \\
                                 & Ministral               & 0.941                  & 0.945                  & +0.004                         & \([-0.040, +0.048]\)                                   & 7   & 5   & 11 \\
                                 & Qwen\tnote{\dag}        & 0.950                  & 1.000                  & +0.050                         & \([+0.020, +0.084]\)                                   & 8   & 15  & 0 \\
                                 & Gemma                   & 0.865                  & 0.878                  & +0.012                         & \([-0.096, +0.103]\)                                   & 13  & 7   & 3 \\
                                 & Granite                 & 0.922                  & 0.922                  & +0.001                         & \([-0.037, +0.038]\)                                   & 5   & 13  & 5 \\
      \midrule
      \multirow{5}{*}{\acs{cot}} & Nemotron                & 0.346                  & 0.269                  & -0.077                         & \([-0.155, +0.008]\)                                   & 8   & 0   & 15 \\
                                 & Ministral               & 0.926                  & \green{10}{0.987}      & \green{10}{+0.060}             & \([+0.017, +0.111]\)                                   & 5   & 18  & 0 \\
                                 & Qwen                    & 0.866                  & \green{15}{0.951}      & \green{15}{+0.085}             & \([+0.029, +0.143]\)                                   & 13  & 6   & 4 \\
                                 & Gemma                   & 0.800                  & \green{13}{0.878}      & \green{13}{+0.078}             & \([+0.001, +0.152]\)                                   & 14  & 4   & 5 \\
                                 & Granite\tnote{\ddag}    & 0.052                  & \green{100}{0.634}     & \green{100}{+0.581}            & \([+0.462, +0.694]\)                                   & 20  & 3   & 0 \\
      \bottomrule
    \end{tabular}

    \begin{tablenotes}[flushleft]
      \setlength\labelsep{0pt}
    \item \emph{Note}:
      Green: \(\Delta\) counts (\(\mathrm{CI}_{\qty{95}{\percent}}\) above zero, unrounded \(\Delta \geq \delta = \num{0.05}\)); red: interval below zero; white: \(\Delta\) does not count (interval includes zero or \(\Delta < \delta\)); darker is larger.
    \item[*] Text groups in which B1 beats (B), ties with (T), or loses to (L)~B0.
    \item[\dag] \(\Delta = \num{13} / \num{262} \approx \num{+0.0496}\), below \(\delta\) although it prints as \num{+0.050}.
    \item[\ddag] Every B0 output ran to the limit of \num{4096} tokens, and four of the \num{67} parse.
    \end{tablenotes}
  \end{threeparttable}
\end{table}

\begin{table}
  \centering

  \begin{threeparttable}
    \caption{Quality \(F_1\) of B0 and B1 on the test parts (C1q).}\label{tab:T4}

    \begin{tabular}{l l *{2}{S[table-format=1.3]} S[table-format=-1.3] c S[table-format=1.2] *{2}{S[table-format=1.3]}}
      \toprule
                                 &                         &                        &                        &                                &                                                        &                                    & \multicolumn{2}{c}{Violating\tnote{\dag}} \\
      \cmidrule(lr){8-9}
      \multirow{-2}{*}{Style}    & \multirow{-2}{*}{Model} & {\multirow{-2}{*}{B0}} & {\multirow{-2}{*}{B1}} & {\multirow{-2}{*}{\(\Delta\)}} & \multirow{-2}{*}{\(\mathrm{CI}_{\qty{95}{\percent}}\)} & {\multirow{-2}{*}{Ratio\tnote{*}}} & {B0}  & {B1} \\
      \midrule
      \multirow{5}{*}{\acs{zs}}  & Nemotron                & 0.901                  & 0.944                  & +0.044                         & \([+0.042, +0.046]\)                                   & 3.04                               & 0.077 & 0.062 \\
                                 & Ministral               & 0.823                  & \red{2}{0.805}         & \red{2}{-0.018}                & \([-0.027, -0.008]\)                                   & 3.07                               & 0.199 & 0.176 \\
                                 & Qwen                    & 0.784                  & 0.775                  & -0.009                         & \([-0.022, +0.003]\)                                   & 3.19                               & 0.316 & 0.209 \\
                                 & Gemma                   & 0.500                  & \green{53}{0.984}      & \green{53}{+0.484}             & \([+0.464, +0.504]\)                                   & 3.12                               & 0.348 & 0.016 \\
                                 & Granite\tnote{\ddag}    & 0.039                  & \green{100}{0.955}     & \green{100}{+0.916}            & \([+0.896, +0.935]\)                                   & 3.24                               & 0.090 & 0.009 \\
      \midrule
      \multirow{5}{*}{\acs{os}}  & Nemotron                & 1.000                  & 1.000                  & 0.000                          & \([\phantom{+}0.000, \phantom{+}0.000]\)               & 2.14                               & 0.000 & 0.000 \\
                                 & Ministral               & 1.000                  & 1.000                  & 0.000                          & \([\phantom{+}0.000, \phantom{+}0.000]\)               & 2.15                               & 0.000 & 0.000 \\
                                 & Qwen                    & 1.000                  & 1.000                  & 0.000                          & \([\phantom{+}0.000, \phantom{+}0.000]\)               & 2.21                               & 0.000 & 0.000 \\
                                 & Gemma                   & 1.000                  & \red{0}{0.998}         & \red{0}{-0.002}                & \([-0.002, -0.001]\)                                   & 2.18                               & 0.000 & 0.000 \\
                                 & Granite                 & 1.000                  & 1.000                  & 0.000                          & \([\phantom{+}0.000, \phantom{+}0.000]\)               & 2.29                               & 0.000 & 0.000 \\
      \midrule
      \multirow{5}{*}{\acs{cot}} & Nemotron                & 0.588                  & \red{33}{0.290}        & \red{33}{-0.298}               & \([-0.340, -0.256]\)                                   & 2.97                               & 0.253 & 0.100 \\
                                 & Ministral               & 0.797                  & 0.830                  & +0.033                         & \([+0.018, +0.047]\)                                   & 3.00                               & 0.162 & 0.148 \\
                                 & Qwen                    & 0.790                  & \green{15}{0.923}      & \green{15}{+0.133}             & \([+0.122, +0.145]\)                                   & 3.12                               & 0.226 & 0.062 \\
                                 & Gemma                   & 0.734                  & \green{26}{0.974}      & \green{26}{+0.240}             & \([+0.220, +0.260]\)                                   & 3.05                               & 0.173 & 0.006 \\
                                 & Granite\tnote{\ddag}    & 0.109                  & \green{53}{0.592}      & \green{53}{+0.483}             & \([+0.437, +0.526]\)                                   & 3.17                               & 0.091 & 0.023 \\
      \bottomrule
    \end{tabular}

    \begin{tablenotes}[flushleft]
      \setlength\labelsep{0pt}
    \item \emph{Note}:
      Green: \(\Delta\) counts (\(\mathrm{CI}_{\qty{95}{\percent}}\) above zero, unrounded \(\Delta \geq \delta = \num{0.05}\)); red: interval below zero; white: \(\Delta\) does not count (interval includes zero or \(\Delta < \delta\)); darker is larger.
    \item[*] B1's input tokens over B0's, within the model.
    \item[\dag] Share of the checked triples that break a domain or range, use an unknown term, or hold a malformed literal.
    \item[\ddag] Of the B0 outputs, \num{615} in \acs{zs} and \num{655} in \acs{cot} ran to the token limit, and \num{15} and \num{51} parse.
    \end{tablenotes}
  \end{threeparttable}
\end{table}

\subsubsection{Truncation and Syntax.}
Because the primary endpoint scores an output that does not parse as empty, a difference in truncation or syntax enters a contrast as a difference in interpretation, and two models show this in opposite directions.
Granite's contrasts that count in \ac{cot} coincide with B0 outputs that ran to the limit of \num{4096} tokens on all \num{30} real rows and all \num{67} paraphrases; scored strictly or salvaged statement by statement, these outputs reach an \(F_1\) of \num{0.00} on the real rows and \num{0.05} on the paraphrases, so one of the four models in which C1p counts in that style owes its gain to B0 not finishing within the limit.
Nemotron's contrasts in \ac{zs} run the other way, since only nine of its \num{30} outputs with the full ontology on the real rows, and \num{30} of its \num{67} on the paraphrases, parse at all, although none of them was truncated.
In every contrast that counts outside Granite, the two conditions differ by at most one parsed row on the log sources.

\subsubsection{Keyword Baseline (C2).}
On the real rows a keyword baseline, whose rules use only the labels of \texttt{logx} and the words its comments quote, reaches \num{0.911} (\ci{0.839}{0.964}), which \num{11} of the \num{30} model cells exceed in their point estimate and only Qwen with the full ontology in \ac{os} (\num{0.995} with \ci{0.984}{1.000}) exceeds with its whole interval, so the real logs are close to a keyword mapping.
On the paraphrases, which avoid those words by construction, the same baseline scores \num{0.00} while \num{12} cells reach \num{0.90} or more and the best reaches \num{1.00}, so the paraphrases, rather than the real rows, show what the models add to keyword rules.

\subsubsection{Quality Rows (C1q).}
On the quality rows the one-shot example leaves no room for a difference, since B1 and B0 both score \num{1.00} there in four of the five models.
The contrasts that count lie in \ac{zs} (Gemma and Granite) and in \ac{cot} (Qwen, Gemma, and Granite); Granite's two rest on B0 outputs cut at the token limit, in \num{615} and \num{655} of the \num{673} rows.
Within each model, the prompts with the full ontology carry \num{2.14} to \num{3.24} times the input tokens of those with the names only.

\subsubsection{Reliability.}
Free Turtle fails in few cells, but where it fails it fails in bulk: in Nemotron's B1 in \ac{zs}; in Granite's \ac{cot} outputs, of which B0's were cut on every log row and B1's parse on only \num{19} of the \num{30} real rows; and in Granite's B0 quality rows in \ac{zs} and \ac{cot}. Outside Granite, the counted quality contrasts differ by at most \num{41} of \num{673} parsed rows.
At temperature \num{0}, with prefix caching off and one request at a time, the three runs of every cell gave byte-identical outputs on all \num{97} log rows, even where they ran on different hosts (\num{20} of \num{30} cells), and every job reproduced its model's development anchors after a \ac{gpu} driver update; the pre-registered repeats therefore found no nondeterminism, and every difference we report is that of the scored run.

\subsubsection{Failure Types.}
The committed failure counts (\cref{tab:T6}, report-only) show where the full ontology changes the output on the real rows and where the example does.
In \ac{zs}, the names alone led the models to give the machine as the component of \num{59} of \num{171} predicted actions and to leave the machine off the event's place in \num{89} of \num{160} events, against five of \num{148} and \num{16} of \num{138} with the full ontology, whose domains and ranges say what each slot takes; components that are no \texttt{logx} individual, by contrast, stay frequent with either vocabulary (\num{74} and \num{67}) and all but vanish with the one-shot example (one and zero).

\begin{table}
  \centering

  \begin{threeparttable}
    \caption{Failure types on the real log rows, summed over the five~\mbox{models}.}\label{tab:T6}

    \begin{tabular}{l *{6}{S[table-format=3.0]}}
      \toprule
                                                            & \multicolumn{2}{c}{\acs{zs}} & \multicolumn{2}{c}{\acs{os}} & \multicolumn{2}{c}{\acs{cot}} \\
      \cmidrule(lr){2-3}\cmidrule(lr){4-5}\cmidrule(lr){6-7}
      \multirow{-2}{*}{Failure type}                        & {B0}                         & {B1}                         & {B0} & {B1} & {B0} & {B1} \\
      \midrule
      Parsed rows (of 150)                                  & 150                          & 129                          & 146  & 142  & 116  & 136 \\
      \quad fewer actions than gold                         & 2                            & 0                            & 0    & 0    & 1    & 8 \\
      \quad as many actions as gold                         & 145                          & 128                          & 143  & 140  & 115  & 128 \\
      \quad more actions than gold                          & 3                            & 1                            & 3    & 2    & 0    & 0 \\
      \quad entailed types, interpretation\tnote{*}         & 52                           & 17                           & 1    & 0    & 49   & 30 \\
      \quad entailed types, transcription\tnote{*}          & 57                           & 1                            & 0    & 0    & 13   & 2 \\
      \midrule
      Predicted actions                                     & 171                          & 148                          & 165  & 156  & 131  & 144 \\
      \quad machine as component                            & 59                           & 5                            & 7    & 0    & 19   & 10 \\
      \quad component not in \texttt{logx}\tnote{\dag}      & 74                           & 67                           & 1    & 0    & 40   & 50 \\
      \qquad written \texttt{<logx:X>}                      & 30                           & 39                           & 0    & 0    & 18   & 25 \\
      \qquad right local name                               & 16                           & 2                            & 0    & 0    & 6    & 20 \\
      \qquad other                                          & 28                           & 26                           & 1    & 0    & 16   & 5 \\
      \midrule
      Events                                                & 160                          & 138                          & 156  & 152  & 124  & 145 \\
      \quad date not one \texttt{xsd:dateTime}\tnote{\ddag} & 87                           & 60                           & 0    & 0    & 31   & 61 \\
      \quad machine not on place\tnote{\S}                  & 89                           & 16                           & 3    & 0    & 92   & 8 \\
      \midrule
      Rows without gold \texttt{restoresPrevious}           & 140                          & 121                          & 136  & 132  & 108  & 127 \\
      \quad predicted with it                               & 8                            & 15                           & 12   & 11   & 1    & 1 \\
      Rows without gold \texttt{revolverPosition}           & 135                          & 114                          & 134  & 132  & 104  & 122 \\
      \quad predicted with it                               & 1                            & 3                            & 0    & 0    & 0    & 0 \\
      \bottomrule
    \end{tabular}

    \begin{tablenotes}[flushleft]
      \setlength\labelsep{0pt}
    \item \emph{Note}:
      Each indented count is part of the nearest less indented one above it.
      The committed type \enquote{fault dropped}, a fault left out of a row that reports it beside another action, is not shown: no real test row reports a fault beside another action.
    \item[*] Predicted superclass types, which scoring ignores.
    \item[\dag] Neither a \texttt{logx} individual nor the machine, split by how it was~\mbox{written}.
    \item[\ddag] The event has no date, more than one, or one that differs from the gold \texttt{xsd:dateTime} value.
    \item[\S] The machine is not among the event's places.
    \end{tablenotes}
  \end{threeparttable}
\end{table}

\subsection{Increments}

\subsubsection{Repair Turn.}
C8 does not hold: one repair turn improved the interpretation detectably in only one of the five models per style, Nemotron in \ac{os} (\num{+0.147} with \ci{+0.030}{+0.313}) and Granite in \ac{zs} (\num{+0.113} with \ci{+0.050}{+0.179}) and in \ac{cot} (\num{+0.233} with \ci{+0.044}{+0.403}), short of the three that the claim requires in a style.
Of the \num{481} rows that received a repair turn, \num{186} came back clean: \num{175} that had violated the ontology and \num{11} that had not parsed.
The other \num{295} still failed the check, \num{17} of them because the repaired output no longer parsed.
The violation rate, which favours V by construction because the feedback names each violating triple, is circular, so we do not report it.
In \ac{os} Ministral gained \num{+0.068}, but from repairs in only two text groups\---too few for its interval's lower bound to rise above zero.

\subsubsection{Constrained Decoding.}
C9 does not hold.
With decoding constrained, the full ontology improved interpretation \(F_1\) detectably over its vocabulary in three of the five models in \ac{zs}\---Nemotron (\num{+0.123} with \ci{+0.024}{+0.216}), Ministral (\num{+0.104} with \ci{+0.036}{+0.180}), and Gemma (\num{+0.068} with \ci{+0.006}{+0.145})\---and in Granite alone in \ac{os} (\num{+0.108} with \ci{+0.015}{+0.207}) and in \ac{cot} (\num{+0.094} with \ci{+0.010}{+0.186}), short of the four that the claim requires in a style.
C9p does not hold either: on the paraphrases the contrast counted in two models in \ac{zs}, Nemotron (\num{+0.121} with \ci{+0.041}{+0.199}) and Ministral (\num{+0.127} with \ci{+0.055}{+0.200}), in none in \ac{os}, and in Ministral alone in \ac{cot} (\num{+0.074} with \ci{+0.002}{+0.170}).
Under free decoding C1 had counted in six of the \num{15} pairs of model and style and C1p in five, while under J's decoding C9 counts in five and C9p in three.
Only one pair counts in both C1 and C9 (Granite in \ac{cot}), and one in both C1p and C9p (Ministral in \ac{cot}).
In \ac{os} and \ac{cot} B1J reached a perfect \(F_1\) on the real rows in seven of the ten cells, so the differences there rest on few text groups: Nemotron and Qwen in \ac{os} (\num{+0.064}) and Qwen in \ac{cot} (\num{+0.055}) exceed \(\delta\), but their rows differ on only three groups, and their intervals' lower bounds stay at exactly zero, as the four-group rule predicts.

\subsubsection{Constrained against Free Decoding.}
Under J every output parses and none is cut, so the cells whose free outputs had failed gain most.
Nemotron's \ac{zs} B1J scores \num{+0.822} (\ci{+0.720}{+0.936}) above B1, of whose real outputs only nine had parsed, and Granite's \ac{cot} B0J scores \num{+0.906} (\ci{+0.814}{+0.990}) above B0, all of whose \num{30} real outputs had been cut.
J fixes more than syntax and length, however, since its schema decides what fills each slot of an action and committed code writes the action \acp{iri}.
Qwen's \ac{zs} B0 had parsed on all \num{30} real rows with none cut, yet B0J scores \num{+0.220} (\ci{+0.167}{+0.276}) above it, and its contrast falls from \num{+0.294} to \num{+0.056}; Nemotron's \ac{zs} contrast, negative under free decoding (\num{-0.283}) because B1's outputs did not parse, becomes the largest of C9 (\num{+0.123}), and Granite's \ac{cot} contrast falls from \num{+0.449} to \num{+0.094}.

\subsubsection{Definition Ladder and Two-Step.}
In K, the first step of the ladder\---\texttt{logx}'s definitions as plain lines beside the names, \(\dif{DJ}{B0J}\)\---raised \(F_1\) detectably in four of the five models in \ac{zs} on the real rows.
The rule's flag is therefore up in that style, and in no other style or on the paraphrases.
No further step counted in any model or style, neither \texttt{logx} in Turtle over its definitions, \(\dif{LJ}{DJ}\), nor the full ontology over \texttt{logx} in Turtle, \(\dif{B1J}{LJ}\); nor did either step differ from the full ontology by \(\delta\) or more with an interval excluding zero, in \(\dif{DJ}{B1J}\) or \(\dif{LJ}{B1J}\).
The two-step decomposition counted in no model against the single step with the same vocabulary, in \(\dif{B0T}{B0J}\) or \(\dif{B1T}{B1J}\), and in three cells it scored lower by more than \(\delta\) with an interval below zero: B1T for Nemotron in \ac{cot} on the paraphrases (\num{-0.059}) and B0T for Ministral in \ac{zs} on both sources (\num{-0.123} with \ci{-0.224}{-0.033} on the real rows).
Within the two-step, the full ontology's addition over its names, \(\dif{B1T}{B0T}\), counted in three, two, and two models on the real rows (\ac{zs}, \ac{os}, and \ac{cot}) and in three, one, and two on the paraphrases; since a flag needs four models in a style, it is up nowhere.

\subsubsection{Adapter.}
In L, the adapter was trained on the dataset ontology and \texttt{logx} and on no log row; two event texts reach its corpus only through \texttt{logx:Fault}'s comment, which B1J's prompt holds too. It stored the ontology:
asked closed-book, it reproduced \num{306} of \num{306} short-answer facts in the wordings it was trained on and \num{148} of \num{153} in a held-out wording, where the base model answered zero and \num{15}.
Given the names only, however, the adapter's interpretation \(F_1\) was not detectably higher than that of the base model served the same way: \(\dif{AJ}{B0JL}\) lay between \num{-0.028} and \num{+0.011}, with no interval above zero in any style on either source.
It also stayed below the ontology in the prompt: \(\dif{AJ}{B1J}\) is negative in every style, and its interval lies wholly below zero in \ac{os} on the real rows (\num{-0.081} with \ci{-0.156}{-0.019}) and in \ac{os} and \ac{cot} on the paraphrases.
Enabling \ac{lora} left the base model's constrained outputs identical to J's in \ac{zs}, but in \ac{cot} only \num{16} of \num{30} real rows came out identical, which is why AJ is compared with B0JL on its own server.

\section{Discussion and Limitations}\label{sec:discussion}

\subsection{What the Gains Rest On}

The increments tell a consistent story about the gains the core measured.
As in the core, syntax and truncation enter two of C8's three counted differences as interpretation: Nemotron's \ac{os} gain comes entirely from rows whose outputs did not parse before the repair and parse after it (\num{26} of \num{30} real rows parse in B1, all of them in V), and Granite's in \ac{cot} coincides with fewer outputs cut at the limit (\num{17} in B1, eight in V), since the repair turn asks for the Turtle alone; only Granite's \ac{zs} gain comes without more outputs parsing or fewer being cut.

Read beside these, J suggests that much of the size of the core's largest counted contrasts came from what its schema and conversion fix for both conditions, rather than from what the full ontology adds to the names once those are fixed; with them fixed, that addition reaches \(\delta\) with an interval above zero in at most three models per style.

K then places what remains in the definitions: the plain-line comments of \texttt{logx} carry the ladder's one flag, and nothing above them (the hierarchy, domains, and ranges of \texttt{logx}, or the manufacturing ontology in full) counts anywhere; since those comments quote the trigger words, it is the step closest to the keyword baseline, and its flag does not carry over to the paraphrases.

L asks the remaining question, whether the ontology can sit in the weights instead of the prompt.
Pulici et al.\ found that adapters compiled from a knowledge graph store its facts but are not found again by similarity retrieval~\cite{pulici2026storage}; here one adapter held the whole ontology and was always applied, so nothing had to be found, yet we detect no use of what it stored when it read new text.
The room for such a use was small, since under J's decoding the ontology in the prompt itself added only \num{+0.056} over the names for this model in \ac{zs}, and \(\dif{AJ}{B0JL}\)'s intervals in \ac{zs} do not exclude a gain of that size; this is a reading of one model, one adapter, and one corpus\---not a claim.

\subsection{For Use}

For a manufacturer who wants a small model to fill a graph from shop-floor text, three lessons follow, all within the limits below:
\begin{enumerate*}[label= (\emph{\alph*})]
\item a contrast between prompts scored on free Turtle measures syntax and length as much as understanding, so the share of outputs that parse and that were cut belongs beside every score;
\item a keyword baseline and paraphrases without the trigger words are needed before a gain is attributed to the ontology, because on the real rows the rules alone come close to the models; and
\item when the output is held to a schema of the ontology's names, the names with their definitions appear to carry most of what the full ontology adds, at a fraction of its tokens; this last point rests on report-only comparisons.
\end{enumerate*}

\subsection{Limitations}

The study has one dataset, \num{30} real rows in \num{23} distinct texts, five models of at most \qty{10}{B} parameters and no larger model for reference, and every contrast is that of one scored run; with so few groups the bootstrap intervals are approximate, and the paraphrases and the development entries were written by an AI assistant.
The extensions were designed after the core results had been read, and K and L are report-only.

In a run that we added after reading the core results, the output limit was \num{16384} instead of \num{4096} tokens.
No output of Granite's \ac{cot} cells was then cut, and every core output reappeared unchanged or, where it had been cut, as the start of a longer one.
\(\Delta\) fell from \num{+0.449} to \num{-0.031} (\ci{-0.176}{+0.138}) on the real rows and from \num{+0.581} to \num{-0.067} (\ci{-0.217}{+0.063}) on the paraphrases, so these two counted contrasts rest on B0's truncation rather than on the ontology; the verdicts, decided at the pre-registered limit, stand.

Three further defects were found after the analysis and change no verdict.
No measure sees an event date written without its datatype, since matching normalizes the value and the validator checks only its lexical form; \num{15} of the \num{809} dates predicted on the real rows carry none, as do \num{88} of \num{1864} on the paraphrases.
The strict parse is RDFLib's, which accepts \acp{iri} that the Turtle grammar forbids, such as one that contains a space: \num{166} of the \num{20608} outputs that parsed contain one, \num{148} of them Ministral's \ac{zs} quality rows with the names only, whose own declaration of the \texttt{xsd:} prefix contains a space.
A parser that kept to the grammar would reject these rows and the \num{3621} true positives they hold, but no verdict could change, because the rows lie in three cells whose contrasts either do not count or, in the one case that could turn (Ministral's \ac{zs} quality rows), would leave three of five models in that style, short of the four that the rule requires.
Finally, in \num{20} calls the run recorded an output that finished normally and parses but could not be written to its Turtle file, because RDFLib refuses to serialize the malformed \acp{iri} it contains, and the frozen run code marked the call as an error; these rows are scored like every other row, and only the error count of their cells includes them.

\section{Related Work}\label{sec:related}

\subsubsection{Ontologies in the Prompt.}
Bhattacharya et al.~\cite{bhattacharya2026ontology} varied the prompting strategy, the structure of the ontology, and the semantics of its labels across three lightweight ontologies and four large models, and found few-shot prompting effective for ontology population while concept hierarchies remained hard to infer; Saki Norouzi et al.~\cite{sakinorouzi2024ontology} report that a modular ontology in the prompt lets a large model extract most of a population's gold triples.
Both studies vary what the prompt carries and score what the model returns, which leaves open how much of a difference between prompts is a difference in syntax; our contrast keeps the vocabulary fixed in both conditions and varies only what the full ontology adds to its names (definitions, hierarchy, domains, and ranges), and it scores an output that does not parse as empty.

\subsubsection{Language Models and RDF.}
Benchmarks of the LLM-KG-Bench line found that even the strongest commercial models fall short of keeping strictly to a requested Turtle output~\cite{frey2023benchmarking,meyer2025llm}, a weakness we expect to be larger in models of at most \qty{10}{B} parameters and that enters any contrast scored on the parsed graph.
Constrained decoding removes it by masking, at each step, the tokens that would leave a grammar; XGrammar~\cite{dong2025xgrammar} implements this for context-free grammars and \ac{json} schemas inside serving engines such as vLLM~\cite{kwon2023efficient}.
Format restrictions can also lower a model's reasoning~\cite{tam2024let}, which is why our constrained comparison runs both conditions under one schema, and why its comparison with free decoding is reported but decides nothing.

\subsubsection{Knowledge Engineering in Manufacturing.}
Domain ontologies are still built and maintained mostly by hand~\cite{hofer2024construction}, and many manufacturing ontologies have been published and compared~\cite{sapel2025review}; language models that generate manufacturing graphs or mappings still need expert review~\cite{schmidt2025llm,schmidt2026llms}, so a human in the loop remains the norm~\cite{wan2024making}.
Maintenance short texts\---the genre closest to our logs\---have a fine-grained annotation schema and benchmark in MaintIE~\cite{bikaun2024maintie}, whose labels form an extraction scheme rather than an OWL ontology that a model could be given in full; our logs come with the dataset's ontology, which lets us ask what that ontology adds.

\subsubsection{Harnesses, Repair, and Parametric Memory.}
The code around a model, often called its harness, can matter as much as the choice of model~\cite{han2026how,lee2026meta,meng2026agent}, and agent frameworks for knowledge graphs combine small models with rules and tools~\cite{jiang2025kg}.
We test the two smallest such increments, one validator turn and a two-step decomposition into a plain-word reading and a mapping, rather than a multi-agent design whose parts could not be told apart on \num{30} rows.
Pulici et al.~\cite{pulici2026storage} compiled a knowledge graph into \ac{lora} adapters~\cite{hu2022lora}, one per entity, and found that the adapters store facts that generalize to new questions but that similarity search finds the right adapter no better than chance; our adapter pilot removes retrieval by always applying one adapter for the whole ontology and asks whether what it stores is used to interpret new text.

\section{Conclusion}

On real production logs of \ac{cip-dmd}, five open models of at most \qty{10}{B} parameters did not interpret the operators' entries detectably better with the full ontology in their prompt than with its names alone, on the real rows (C1), the paraphrases (C1p), or the quality data (C1q).
C1p holds in \ac{cot}, where it counts in four of the five models, one of them Granite through B0 outputs cut at the token limit, whose contrasts vanish when the limit is \num{16384} tokens (post hoc).
A repair turn with the validator's feedback (C8) counts in one of the five models per style, two of the three through syntax or truncation; with decoding constrained to one schema of the actions (C9 and C9p), the full ontology's addition over its names counts in at most three of the five models per style.
Of the ladder's steps from the names to the full ontology, only the definitions as plain lines count (in \ac{zs} on the real rows), and an adapter that stores the ontology shows no detectable effect on interpretation; both are report-only.
A keyword baseline that scores \num{0.911} on the real rows and \num{0.00} on the paraphrases shows how close the real logs are to keyword rules, and the reliability and cost layers show where free Turtle fails and what the full ontology costs in tokens.
What the measured gains rest on, in this dataset, is the output form, the definitions, and the trigger words they quote, more than the ontology's structure; an adapter trained on use rather than on the ontology's facts, and a second dataset, are the next steps.

\section*{Use of Generative AI}

Claude Opus 5.5~\cite{anthropic2026introducing} was utilized to assist with sections of this Work: drafting the paraphrases (\cref{sec:data}), writing the development entries, helping write the code and revise and proofread the text, and suggesting some of the references, each of which the authors checked against its source.
The authors reviewed all generated content, checked every printed number against the result files, and take full responsibility for the Work.

\paragraph*{Supplemental Material Statement:}
The \ac{cip-dmd} dataset is public~\cite{jourdan2024new}; \texttt{logx}, the annotation guide, the paraphrase set, the frozen pipeline, and the registry of every printed number will be released upon publication, once our organization's release approval is~complete.

\bibliographystyle{splncs04}
\bibliography{form-definitions-structure}

\end{document}